\pdfoutput=1
\documentclass[twoside,11pt]{article}
\usepackage[preprint]{jmlr2e}
\usepackage[T1]{fontenc}
\usepackage[utf8]{inputenc}
\usepackage{array}
\usepackage{booktabs}
\usepackage{siunitx}
\usepackage{xspace}
\usepackage{listings}
\usepackage{longtable}
\usepackage{placeins}
\usepackage{xcolor}
\usepackage[capitalise,noabbrev]{cleveref}

\graphicspath{{figures/}}
\definecolor{codeback}{HTML}{F6F6F3}
\definecolor{codeframe}{HTML}{C9C9C2}
\definecolor{codekeyword}{HTML}{0072B2}
\definecolor{codestring}{HTML}{B4521A}
\definecolor{codecomment}{HTML}{6B6B6B}
\definecolor{codeclass}{HTML}{00735C}
\lstdefinestyle{python}{language=Python, basicstyle=\small\ttfamily, columns=fullflexible, keepspaces=true,
        showstringspaces=false, keywordstyle=\color{codekeyword}, stringstyle=\color{codestring},
        commentstyle=\color{codecomment}\itshape, emph={GridSearchCV, WeightedAnDE}, emphstyle=\color{codeclass},
        backgroundcolor=\color{codeback}, frame=single, frameround=tttt, rulecolor=\color{codeframe},
        framerule=0.4pt, framesep=3pt, xleftmargin=4pt, xrightmargin=4pt, aboveskip=6pt, belowskip=3pt}
\lstnewenvironment{pycode}{\lstset{style=python}}{}

\newcommand{\AnDE}[1][n]{\ensuremath{\text{\textup{A}}#1\text{\textup{DE}}}\xspace}
\newcommand{\AnJE}[1][n]{\ensuremath{\text{\textup{A}}#1\text{\textup{JE}}}\xspace}
\newcommand{\ALRn}{\ensuremath{\text{\textup{ALR}}^n}\xspace}

\newcommand{\NB}{\ensuremath{\text{\textup{NB}}}\xspace}
\newcommand{\skbayes}{\textsc{scikit-bayes}\xspace}
\newcommand{\sklearn}{\textsc{scikit-learn}\xspace}
\newcommand{\Y}{$\bullet$}
\newcommand{\N}{\textcolor{black!28}{$\cdot$}}

\title{scikit-bayes: Generative and Hybrid Semi-Naive Bayesian Classifiers in Python}

\author{\name Pablo Torrijos \email pablo.torrijos@uclm.es \\
        \name \'Oscar Alcarria \email oscar.alcarria@uclm.es \\
        \name Jos\'e A. G\'amez \email jose.gamez@uclm.es \\
        \name Jos\'e M. Puerta \email jose.puerta@uclm.es \\
        \addr Departamento de Sistemas Inform\'aticos, Universidad de Castilla-La Mancha, Albacete, Spain}

\ShortHeadings{scikit-bayes}{Torrijos, Alcarria, G\'amez, and Puerta}
\firstpageno{1}

\begin{document}
\maketitle

\begin{abstract}
\skbayes provides a range of semi-naive Bayesian network classifiers in Python that conform to the \sklearn API. They rely on reducing the estimation of all conditionals given attribute parents to Naive Bayes on suitably relabelled data, so that continuous attributes can keep Gaussian conditionals whatever the order. On this basis, \skbayes implements the Averaged $n$-Dependence Estimators (\AnDE) of all orders, the Averaged $n$-Join Estimators (\AnJE) that replace their arithmetic mean with a geometric one, the Tree-Augmented Naive Bayes (TAN) and the $k$-Dependence Bayesian classifier (KDB), each with hybrid versions whose discriminative weights are estimated at up to four levels of specificity. Also included are a Naive Bayes for attributes of mixed types and the discretisation algorithm of Fayyad and Irani. \skbayes complies with the \sklearn test suite for all estimators, is distributed under a BSD-3 licence and is tested on Linux, macOS and Windows. For Naive Bayes, TAN and the \AnDE family, the predicted class over 104 datasets agrees with ten other implementations (Java, R, C++ and Python) for over 97\% of test instances in the median dataset. As a median, it trains 4 to 51 times faster than seven of these implementations and more than 100 times faster than bayesclass, pyAgrum and pgmpy, and its peak memory stays below 300~MB in 85\% of the runs.
\end{abstract}


\section{Introduction} \label{sec:intro}
Semi-naive Bayesian classifiers relax the assumption of Naive Bayes (\NB) that the attributes are independent given the class. The Tree-Augmented Naive Bayes~\citep[TAN;][]{Friedman1997TAN} and the $k$-Dependence Bayesian classifier~\citep[KDB;][]{Sahami1996KDB} learn a structure in which each attribute has at most one (TAN) or $k$ (KDB) other attributes as parents. The Averaged $n$-Dependence Estimators~\citep[\AnDE;][]{Webb2005AODE,Webb2011AnDE} average instead the models in which all attributes depend on the same $n$ super-parents, plus the class, and thus retain generative estimation in closed form and well-calibrated posterior probabilities. Further variants replace the arithmetic mean with a geometric mean (the Averaged $n$-Join Estimators, \AnJE), and the hybrid ones combine generative models with estimated discriminative parameters~\citep[e.g., accelerated higher-order logistic regression, \ALRn;][]{Zaidi2016ALRn,Zaidi2017Efficient}. \skbayes implements all of them and can keep continuous attributes Gaussian at any order, whereas the other implementations provide only one or a few (\cref{tab:software}).

\AnDE[1] and \AnDE[2] are in a Weka~\citep{Hall2009Weka} package, and TAN in the standard distribution. BayesNet~\citep{Montanana2024BayesNet} provides all three and KDB, with boosted versions; bnclassify~\citep{Mihaljevic2018bnclassify} includes \AnDE[1] and weighted \NB~\citep[WANBIA;][]{Zaidi2013Weighted}. \AnJE and \ALRn are in the code of~\citet{Zaidi2016ALRn}. endgame-ml~\citep{Hamilton2026Endgame} and bayesclass~\citep{Montanana2022bayesclass} contain TAN and KDB, the latter with a variant of \AnDE[1] that takes a vote of the components instead of their average, and the general-purpose packages pyAgrum~\citep{Ducamp2020pyAgrum}, pgmpy~\citep{Ankan2024pgmpy} and bnlearn~\citep{Scutari2010bnlearn} contain \NB and TAN. Apart from the Gaussian \NB of Weka and \sklearn, all work on discretised attributes, and none contains the arithmetic hybrid models. \skbayes conforms to the \sklearn API~\citep{Pedregosa2011Sklearn} for pre-processing, pipelines and cross-validation, and ran all the models of the family compared by~\citet{Torrijos2026Survey}.

\begin{table}[htbp]
    \caption{Public implementations of the \AnDE family and of TAN and KDB. Orders refer to the arithmetic ensemble (0 is \NB); \NB under Gaussian means for \NB only.} \label{tab:software}
    \centering
    \setlength{\tabcolsep}{5pt}
    \resizebox{0.88\linewidth}{!}{%
    \begin{tabular}{@{}l l c c c c c c c c c c c@{}}
        \toprule
        & & \multicolumn{4}{c}{\textsc{\bfseries Order of \AnDE}} & & \multicolumn{3}{c}{\textsc{\bfseries Weights on}} & & & \\
        \cmidrule(lr){3-6} \cmidrule(lr){8-10}
        \textsc{\bfseries Implementation} & \textsc{\bfseries Language} & 0 & 1 & 2 & $\geq 3$ & \textsc{\bfseries \AnJE} & \NB & \AnJE & \AnDE & \textsc{\bfseries Gaussian} & \textsc{\bfseries TAN} & \textsc{\bfseries KDB} \\
        \midrule
        \sklearn & Python & \Y & \N & \N & \N & \N & \N & \N & \N & \NB & \N & \N \\
        pyAgrum, pgmpy, bnlearn & Python, R & \Y & \N & \N & \N & \N & \N & \N & \N & \N & \Y & \N \\
        endgame-ml & Python & \Y & \N & \N & \N & \N & \N & \N & \N & \N & \Y & \Y \\
        bayesclass & Python & \N & Vote & \N & \N & \N & \N & \N & \N & \N & \Y & \Y \\
        bnclassify & R & \Y & \Y & \N & \N & \N & \Y & \N & \N & \N & \Y & \Y \\
        Weka & Java & \Y & \Y & \Y & \N & \N & \N & \N & \N & \NB & \Y & \N \\
        BayesNet & C++ & \N & \Y & \Y & \N & \N & \N & \N & \N & \N & \Y & \Y \\
        ALR code & Java & \Y & \Y & \Y & 3, 4 & \Y & \N & \Y & \N & \N & \N & \N \\
        \midrule
        \skbayes & Python & \Y & \Y & \Y & \Y & \Y & \Y & \Y & \Y & \Y & \Y & \Y \\
        \bottomrule
    \end{tabular}}
\end{table}

\section{Design} \label{sec:design}
Given $n$ super-parents $P$, each component is a \NB classifier for an augmented label $\tilde{C} = (C, \mathbf{X}^{\downarrow P})$, with the other variables as attributes~\citep{Torrijos2026FedAnDE}; that is,
\begin{equation} \label{eq:spode}
    \mathbb{P}(c, \mathbf{x}) = \mathbb{P}(c, \mathbf{x}^{\downarrow P}) \prod_{j \notin P} \mathbb{P}(x_j \mid c, \mathbf{x}^{\downarrow P}),
\end{equation}
with a Gaussian, categorical or Bernoulli conditional for each attribute according to its type; \texttt{MixedNB}, the \NB of the library, is the case $P = \emptyset$. The tables for each component are computed with Numba routines~\citep{Lam2015Numba}, and include only values of $\tilde{C}$ occurring in training, so the storage required is bounded by the data. For different orders only the cardinality of $\tilde{C}$ and the number of components differ, so the same code is used for all. All continuous attributes except the discretised super-parents remain Gaussian, which generalises the approach of~\citet{Flores2009GaodeHaode} beyond order 1. \texttt{TAN} and \texttt{KDB} use the same reduction with the learned parents as $P$, so their continuous children also remain Gaussian.

The generative ensembles are \texttt{AnDE} and \texttt{AnJE}, with arithmetic or geometric means; \texttt{ALR} and \texttt{WeightedAnDE} are their hybrids with discriminative weights, which \texttt{WeightedAnDE} fits jointly or per component. \texttt{GaussianAnJE} and \texttt{GaussianALR} apply the geometric mean to the Gaussian and other factors. In \texttt{WeightedAnDE} the weights may be specific to each component, value of the super-parents, value of $C$ or of $\tilde{C}$, and \texttt{ALR} has three levels~\citep{Zaidi2016ALRn,Zaidi2017Efficient}. To fit the weights, L-BFGS-B minimises the negative conditional log-likelihood with analytic derivatives, also for \texttt{WeightedNB}, \texttt{WeightedTAN} and \texttt{WeightedKDB}.

Continuous attributes can be discretised by minimum description length~\citep[MDL;][]{Fayyad1993Discretization} with \texttt{MDLPDiscretizer} or \texttt{DecisionTreeDiscretizer}. All classifiers accept strings, missing values and sample weights; \NB, TAN, KDB and weighted models give tables (\texttt{to\_dot}, \texttt{conditional\_table}, \texttt{weight\_table}), and all have the \sklearn methods:
\begin{pycode}
from sklearn.model_selection import GridSearchCV
from skbn import WeightedAnDE
grid = {"n_dependence": [1, 2], "weight_level": [1, 4]}
search = GridSearchCV(WeightedAnDE(), grid)
search.fit(X, y)  # X may mix continuous, categorical and missing values
\end{pycode}

\begin{figure}[!t]
    \centering
    \includegraphics[width=\linewidth]{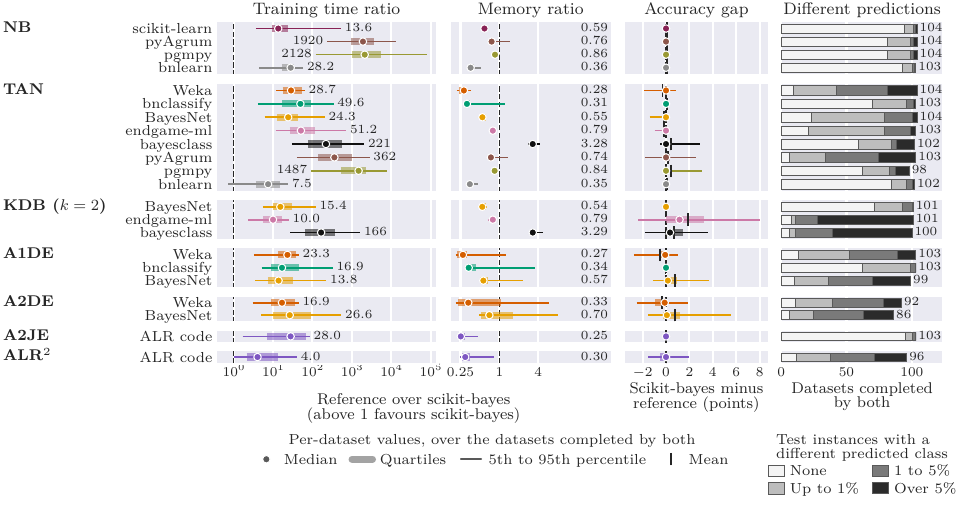}
    \caption{\skbayes against each implementation over the datasets both completed. Numbers are medians and dataset counts.} \label{fig:summary}
\end{figure}

\section{Comparison with Existing Implementations} \label{sec:comparison}
\skbayes was benchmarked against the implementations in~\cref{tab:software} (versions and settings in \cref{tab:configs}), and \NB also against \texttt{CategoricalNB} of \sklearn. The 104 datasets came from the collection used by~\citet{Torrijos2026Survey}, which lists them with their OpenML versions in its deposit of results~\citep{Torrijos2026andeResults}, with up to a million instances and \num{1776} attributes. All implementations were given identical data, with continuous attributes discretised once (MDL), and the same five stratified folds. Each fit ran as a separate single-threaded process, with limits of twelve hours and 30~GB (\cref{app:protocol,app:results}).

\begin{figure}[!t]
    \centering
    \includegraphics[width=\linewidth]{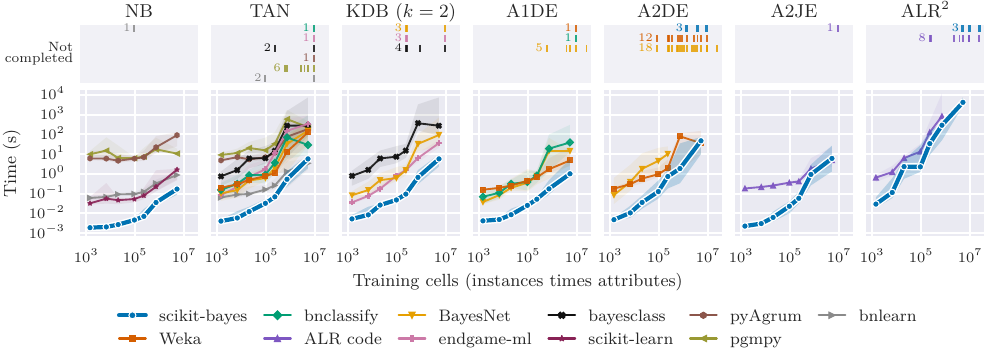}
    \caption{Training time against training size: median and interquartile range per bin of at least five completed datasets; the strips mark those not completed.} \label{fig:bench}
\end{figure}

For \NB, TAN and the \AnDE family, \skbayes predicted the same class as \sklearn, bnclassify, pgmpy and bnlearn for virtually all test instances, and as the others for over 97\%, median over datasets (\cref{fig:summary,tab:comparison}), with mean accuracies within one point. For KDB, the same was true of BayesNet, which also uses the algorithm of~\citet{Sahami1996KDB}, but endgame-ml and bayesclass disagreed more often and were less accurate.

Training time for \skbayes was lower than for all other implementations on all but a few datasets and size bins (\cref{fig:bench}), 4 to 51 times lower than most, and 170 to 2100 times lower than bayesclass, pyAgrum and pgmpy. \skbayes completed as many datasets as any other implementation, and the upper bins of implementations that failed on the largest datasets omit them, which favours their curves. Regarding memory, Python with Numba and \sklearn loaded takes about 240~MB before any data is read (140~MB with \sklearn alone), more than the others need on small datasets, except bayesclass. This cost is fixed, so the peak of \skbayes stayed below 300~MB in 85\% of the runs, and in the largest size bin the \AnDE[2] of Weka needed 3.6 times as much (\cref{fig:ratios}).

\section{Development and Quality} \label{sec:quality}
\skbayes 1.5.0 can be obtained from GitHub\footnote{\url{https://github.com/ptorrijos99/scikit-bayes}}, PyPI and Zenodo~\citep{Torrijos2026skbnZenodo}, and is BSD-3 licensed. Linters and unit tests run on every push and pull request, on Linux, macOS and Windows, with the minimum and latest dependencies. Besides the \sklearn estimator tests, these compare \texttt{MixedNB} with \sklearn, \AnDE with exhaustive enumeration, the Gaussian conditionals of \texttt{TAN} and \texttt{KDB} with direct estimates, analytic derivatives with numerical approximation, and posteriors and structure with Weka, pgmpy and pyAgrum; line and branch coverage is 97\%.

An installation can be checked with \texttt{python -m skbn}. A user guide, API documentation and examples are online\footnote{\url{https://ptorrijos99.github.io/scikit-bayes/}}. New estimators are added through reviewed pull requests following the contributor guide, as were \texttt{TAN} and \texttt{KDB}. Ensemble selection in high dimensions, and federated fitting of the per-component hybrid~\citep{Torrijos2026WAFL}, are planned next.

\acks{{\raggedright This work was supported by PID2025-172960NB-C31 (MICIU/AEI/10.13039/501100011033), PID2022-139293NB-C32 (MICIU/AEI/10.13039/501100011033 and ERDF, EU), FPU21/01074 (MICIU/AEI/10.13039/501100011033 and ESF+), and 2025-GRIN-38476 (Universidad de Castilla-La Mancha and ERDF A way of making Europe). The authors have no competing interests to declare.\par}}

\appendix
\crefalias{section}{appendix}

\section{Benchmark Protocol} \label{app:protocol}
\begin{table}[!htbp]
    \caption{Benchmark datasets: instances $m$, attributes $d$ (numeric and categorical before discretisation), classes $o$, and source (OpenML identifier).} \label{tab:datasets}
    \centering
    \setlength{\tabcolsep}{3pt}
    \resizebox{\linewidth}{!}{%
    \begin{tabular}{@{}l S[table-format=7.0] S[table-format=4.0] S[table-format=4.0] S[table-format=2.0] S[table-format=3.0] r @{\hspace{1.5em}}c@{\hspace{1.5em}} l S[table-format=7.0] S[table-format=4.0] S[table-format=4.0] S[table-format=2.0] S[table-format=3.0] r@{}}
    \toprule
    \textsc{\bfseries Dataset} & {$m$} & {$d$} & {\textsc{\bfseries Num.}} & {\textsc{\bfseries Cat.}} & {$o$} & \textsc{\bfseries Source} & & \textsc{\bfseries Dataset} & {$m$} & {$d$} & {\textsc{\bfseries Num.}} & {\textsc{\bfseries Cat.}} & {$o$} & \textsc{\bfseries Source} \\
    \midrule
    Abalone & 4177 & 8 & 7 & 1 & 3 & \href{https://www.openml.org/d/1557}{1557} & & Lung Cancer & 32 & 56 & 0 & 56 & 3 & \href{https://www.openml.org/d/163}{163} \\
    Adult & 48842 & 14 & 6 & 8 & 2 & \href{https://www.openml.org/d/1590}{1590} & & Lymphography & 148 & 18 & 3 & 15 & 4 & \href{https://www.openml.org/d/10}{10} \\
    Amazon Employee & 32769 & 9 & 0 & 9 & 2 & \href{https://www.openml.org/d/4135}{4135} & & MADELON & 2600 & 500 & 500 & 0 & 2 & \href{https://www.openml.org/d/1485}{1485} \\
    Annealing & 898 & 38 & 6 & 32 & 5 & \href{https://www.openml.org/d/2}{2} & & MAGIC & 19020 & 10 & 10 & 0 & 2 & \href{https://www.openml.org/d/1120}{1120} \\
    Audiology & 226 & 69 & 0 & 69 & 24 & \href{https://www.openml.org/d/7}{7} & & Marketing & 8993 & 13 & 12 & 1 & 9 & \href{https://www.openml.org/d/47588}{47588} \\
    Auto Imports & 205 & 25 & 15 & 10 & 6 & \href{https://www.openml.org/d/9}{9} & & MFeat Factors & 2000 & 216 & 216 & 0 & 10 & \href{https://www.openml.org/d/12}{12} \\
    Balance Scale & 625 & 4 & 4 & 0 & 3 & \href{https://www.openml.org/d/11}{11} & & MicroMass & 571 & 1300 & 1300 & 0 & 20 & \href{https://www.openml.org/d/1515}{1515} \\
    Bank Marketing & 45211 & 16 & 7 & 9 & 2 & \href{https://www.openml.org/d/1461}{1461} & & Mozilla4 & 15545 & 4 & 4 & 0 & 2 & \href{https://www.openml.org/d/1046}{1046} \\
    Banknote & 1372 & 4 & 4 & 0 & 2 & \href{https://www.openml.org/d/1462}{1462} & & Mushrooms & 8124 & 22 & 0 & 22 & 2 & \href{https://www.openml.org/d/24}{24} \\
    Bioresponse & 3751 & 1776 & 1776 & 0 & 2 & \href{https://www.openml.org/d/4134}{4134} & & Musk1 & 476 & 166 & 166 & 0 & 2 & \href{https://www.openml.org/d/40665}{40665} \\
    Blood Transfusion & 748 & 4 & 4 & 0 & 2 & \href{https://www.openml.org/d/1464}{1464} & & Musk2 & 6598 & 166 & 166 & 0 & 2 & \href{https://www.openml.org/d/1116}{1116} \\
    Breast (Wisconsin) & 699 & 9 & 9 & 0 & 2 & \href{https://www.openml.org/d/15}{15} & & Nettalk & 5404 & 5 & 5 & 0 & 2 & \href{https://www.openml.org/d/1489}{1489} \\
    Car & 1728 & 6 & 0 & 6 & 4 & \href{https://www.openml.org/d/40975}{40975} & & New Thyroid & 215 & 5 & 5 & 0 & 3 & \href{https://www.openml.org/d/40682}{40682} \\
    Census-Income & 299285 & 40 & 12 & 28 & 2 & \href{https://www.openml.org/d/4535}{4535} & & Nomao & 34465 & 118 & 89 & 29 & 2 & \href{https://www.openml.org/d/1486}{1486} \\
    CNAE-9 & 1080 & 856 & 856 & 0 & 9 & \href{https://www.openml.org/d/1468}{1468} & & Nursery & 12960 & 8 & 0 & 8 & 5 & \href{https://www.openml.org/d/26}{26} \\
    Contact Lenses & 24 & 4 & 0 & 4 & 3 & \href{https://www.openml.org/d/1419}{1419} & & Optical Digits & 5620 & 48 & 48 & 0 & 10 & \href{https://www.openml.org/d/28}{28} \\
    Contraceptive & 1473 & 9 & 2 & 7 & 3 & \href{https://www.openml.org/d/23}{23} & & Ozone Level 8hr & 2534 & 72 & 72 & 0 & 2 & \href{https://www.openml.org/d/1487}{1487} \\
    Covertype & 581012 & 54 & 10 & 44 & 7 & \href{https://www.openml.org/d/1596}{1596} & & PC1 & 1109 & 21 & 21 & 0 & 2 & \href{https://www.openml.org/d/1068}{1068} \\
    Credit Screening & 690 & 15 & 6 & 9 & 2 & \href{https://www.openml.org/d/29}{29} & & Pen Digits & 10992 & 16 & 16 & 0 & 10 & \href{https://www.openml.org/d/32}{32} \\
    Cylinder Bands & 540 & 37 & 18 & 19 & 2 & \href{https://www.openml.org/d/6332}{6332} & & Phishing & 11055 & 30 & 0 & 30 & 2 & \href{https://www.openml.org/d/4534}{4534} \\
    Dermatology & 366 & 34 & 1 & 33 & 6 & \href{https://www.openml.org/d/35}{35} & & Pima Diabetes & 768 & 8 & 8 & 0 & 2 & \href{https://www.openml.org/d/37}{37} \\
    EEG Eye & 14980 & 14 & 14 & 0 & 2 & \href{https://www.openml.org/d/1471}{1471} & & Pioneer & 9150 & 36 & 29 & 7 & 57 & \href{https://www.openml.org/d/48341}{48341} \\
    Electricity & 45312 & 8 & 7 & 1 & 2 & \href{https://www.openml.org/d/151}{151} & & Plants Shape & 1600 & 64 & 64 & 0 & 100 & \href{https://www.openml.org/d/1492}{1492} \\
    FARS & 100968 & 29 & 5 & 24 & 8 & \href{https://www.openml.org/d/40672}{40672} & & Poker Hand & 1025010 & 10 & 10 & 0 & 10 & \href{https://www.openml.org/d/1567}{1567} \\
    Flare & 1066 & 11 & 0 & 11 & 6 & \href{https://www.openml.org/d/46174}{46174} & & Postoperative & 90 & 8 & 0 & 8 & 3 & \href{https://www.openml.org/d/34}{34} \\
    Gas Drift & 13910 & 128 & 128 & 0 & 6 & \href{https://www.openml.org/d/1476}{1476} & & Primary Tumor & 339 & 17 & 0 & 17 & 21 & \href{https://www.openml.org/d/171}{171} \\
    German & 1000 & 20 & 7 & 13 & 2 & \href{https://www.openml.org/d/31}{31} & & Promoters & 106 & 57 & 0 & 57 & 2 & \href{https://www.openml.org/d/164}{164} \\
    Gesture Phase & 9873 & 32 & 32 & 0 & 5 & \href{https://www.openml.org/d/4538}{4538} & & QSAR & 1055 & 41 & 41 & 0 & 2 & \href{https://www.openml.org/d/1494}{1494} \\
    GINA Agnostic & 3468 & 970 & 970 & 0 & 2 & \href{https://www.openml.org/d/1038}{1038} & & Satimage & 6430 & 36 & 36 & 0 & 6 & \href{https://www.openml.org/d/182}{182} \\
    Glass & 214 & 9 & 9 & 0 & 6 & \href{https://www.openml.org/d/41}{41} & & Scene & 2407 & 294 & 294 & 0 & 2 & \href{https://www.openml.org/d/312}{312} \\
    Haberman & 306 & 3 & 2 & 1 & 2 & \href{https://www.openml.org/d/43}{43} & & Segment & 2310 & 19 & 19 & 0 & 7 & \href{https://www.openml.org/d/36}{36} \\
    Heart (Cleveland) & 303 & 13 & 6 & 7 & 2 & \href{https://www.openml.org/d/49}{49} & & Shuttle & 58000 & 9 & 9 & 0 & 7 & \href{https://www.openml.org/d/40685}{40685} \\
    Hepatitis & 155 & 19 & 6 & 13 & 2 & \href{https://www.openml.org/d/55}{55} & & Sick-Euthyroid & 3772 & 29 & 7 & 22 & 2 & \href{https://www.openml.org/d/38}{38} \\
    Hill-Valley & 1212 & 100 & 100 & 0 & 2 & \href{https://www.openml.org/d/1479}{1479} & & Sonar & 208 & 60 & 60 & 0 & 2 & \href{https://www.openml.org/d/40}{40} \\
    Horse Colic & 368 & 26 & 23 & 3 & 2 & \href{https://www.openml.org/d/25}{25} & & Soybean & 683 & 35 & 0 & 35 & 19 & \href{https://www.openml.org/d/42}{42} \\
    House Votes 84 & 435 & 16 & 0 & 16 & 2 & \href{https://www.openml.org/d/56}{56} & & Spambase & 4601 & 57 & 57 & 0 & 2 & \href{https://www.openml.org/d/44}{44} \\
    Hungarian & 294 & 13 & 6 & 7 & 2 & \href{https://www.openml.org/d/51}{51} & & Splice & 3190 & 60 & 0 & 60 & 3 & \href{https://www.openml.org/d/46}{46} \\
    Hypothyroid & 3772 & 29 & 7 & 22 & 4 & \href{https://www.openml.org/d/57}{57} & & Steel Plates & 1941 & 27 & 27 & 0 & 7 & \href{https://www.openml.org/d/40982}{40982} \\
    Ionosphere & 351 & 34 & 34 & 0 & 2 & \href{https://www.openml.org/d/59}{59} & & Synthetic Control & 600 & 60 & 60 & 0 & 6 & \href{https://www.openml.org/d/377}{377} \\
    Iris & 150 & 4 & 4 & 0 & 3 & \href{https://www.openml.org/d/61}{61} & & TA Evaluation & 151 & 5 & 3 & 2 & 3 & \href{https://www.openml.org/d/48}{48} \\
    ISOLET & 7797 & 617 & 617 & 0 & 26 & \href{https://www.openml.org/d/300}{300} & & Texture & 5500 & 40 & 40 & 0 & 11 & \href{https://www.openml.org/d/40499}{40499} \\
    Japanese Vowels & 9961 & 14 & 14 & 0 & 9 & \href{https://www.openml.org/d/375}{375} & & Theorem Proving & 6118 & 51 & 51 & 0 & 6 & \href{https://www.openml.org/d/1475}{1475} \\
    JM1 & 10885 & 21 & 21 & 0 & 2 & \href{https://www.openml.org/d/1053}{1053} & & Thyroid & 9172 & 28 & 7 & 21 & 6 & \href{https://www.openml.org/d/47589}{47589} \\
    KC1 & 2109 & 21 & 21 & 0 & 2 & \href{https://www.openml.org/d/1067}{1067} & & Tic-Tac-Toe & 958 & 9 & 0 & 9 & 2 & \href{https://www.openml.org/d/50}{50} \\
    KDD Upselling & 50000 & 230 & 192 & 38 & 2 & \href{https://www.openml.org/d/1114}{1114} & & Vehicle & 846 & 18 & 18 & 0 & 4 & \href{https://www.openml.org/d/54}{54} \\
    KR vs K & 28056 & 6 & 0 & 6 & 18 & \href{https://www.openml.org/d/46173}{46173} & & Volcanoes & 8753 & 3 & 3 & 0 & 5 & \href{https://www.openml.org/d/1538}{1538} \\
    KR vs KP & 3196 & 36 & 0 & 36 & 2 & \href{https://www.openml.org/d/3}{3} & & Vowel & 990 & 12 & 10 & 2 & 11 & \href{https://www.openml.org/d/307}{307} \\
    Labor & 57 & 16 & 8 & 8 & 2 & \href{https://www.openml.org/d/4}{4} & & Wall-Following & 5456 & 24 & 24 & 0 & 4 & \href{https://www.openml.org/d/1497}{1497} \\
    LED & 500 & 7 & 7 & 0 & 10 & \href{https://www.openml.org/d/40496}{40496} & & Waveform-5000 & 5000 & 40 & 40 & 0 & 3 & \href{https://www.openml.org/d/60}{60} \\
    Letter & 20000 & 16 & 16 & 0 & 26 & \href{https://www.openml.org/d/6}{6} & & Wine & 178 & 13 & 13 & 0 & 3 & \href{https://www.openml.org/d/187}{187} \\
    Liver (BUPA) & 345 & 6 & 6 & 0 & 2 & \href{https://www.openml.org/d/8}{8} & & Yeast & 1484 & 8 & 8 & 0 & 10 & \href{https://www.openml.org/d/181}{181} \\
    Localization & 164860 & 7 & 5 & 2 & 11 & \href{https://www.openml.org/d/1483}{1483} & & Zoo & 101 & 16 & 1 & 15 & 7 & \href{https://www.openml.org/d/62}{62} \\
    \bottomrule
    \end{tabular}}
\end{table}

\begin{itemize}
    \item \emph{Datasets.} The 104 datasets (\cref{tab:datasets}) come from OpenML. Any continuous attributes were discretised once, using the MDL discretiser of~\citet{Fayyad1993Discretization}, and missing values were treated as an additional state of the corresponding discrete attribute. This discretisation allows all implementations to be run on exactly the same nominal data. The same five stratified folds were used by all implementations, saved in ARFF format (for the Java tools) or CSV.
    \item \emph{Execution.} All implementations were run single-threaded (BayesNet was also built to run that way), as a separate process for each fold, each limited to twelve hours.
    \item \emph{Memory.} Memory was restricted to 30~GB per fold, or 28~GB heap space for the Java tools, and a fit that used more than this was counted as a failure. Peak memory is the maximum resident memory used by the process and all its subprocesses, sampled at 20~ms intervals, and so also includes the amount required by the language runtime.
    \item \emph{Training time.} This is the time taken by the relevant function to learn the model from the training data: \texttt{buildClassifier} for Weka and the ALR code; structure learning plus parameter estimation for bnclassify and bnlearn; \texttt{fit} for BayesNet and the Python libraries. The times of \skbayes do not include the one-off compilation of its Numba functions.
    \item \emph{Predictions.} Test set accuracy and predictions are based on the probabilities of each class returned for the test fold. All implementations return these probabilities except bayesclass, which returns only the most likely class.
\end{itemize}

Parameters used to run each implementation are shown in \cref{tab:configs}. All implementations estimated the conditional probability tables with additive smoothing of one pseudo-count (for \AnJE[2] and \ALRn, with the m-estimates of~\citet{Zaidi2016ALRn} and $m=1$); for KDB, $k=2$ parents per attribute and no cut-off on the mutual information were used. For bayesclass, an incompatible progress-bar argument for pgmpy had to be fixed, and all possible states of each attribute were passed, to prevent errors during inference if a value did not occur in a particular fold. The results for its voting \AnDE[1], a different model, are not directly comparable, and so have not been included. Attributes with only one state were not passed to pyAgrum, since it requires at least two states per variable and leaving them out has no effect on posterior probabilities. For bnlearn, \texttt{custom.fit} was used to ensure that smoothing added one to each cell of each table, rather than dividing it across the table. The R package AnDE~\citep{Ranuva2013AnDE} is no longer available on CRAN (archived in 2022) and returns only predicted classes; it also currently fails under version 4.4 of R, so it was excluded.

\begin{table}[!tb]
    \caption{Configuration of each implementation in the benchmark.} \label{tab:configs}
    \centering
    \footnotesize
    \begin{tabular}{@{}l l >{\raggedright\arraybackslash}p{9.2cm}@{}}
        \toprule
        \textsc{\bfseries Implementation} & \textsc{\bfseries Version} & \textsc{\bfseries Configuration} \\
        \midrule
        \skbayes & 1.5.0 & \texttt{MixedNB()}, \texttt{AnDE(n\_dependence=1, 2)}, \texttt{AnJE(n\_join=2)}, \texttt{ALR(n\_join=2)}, \texttt{TAN()}, \texttt{KDB(k=2)}, all attributes declared categorical, default parameters \\
        Weka & 3.8.6 & \texttt{A1DE} and \texttt{A2DE} of the AnDE package 1.2.1 with default options; TAN as \texttt{BayesNet} with the \texttt{TAN} search, the \texttt{BAYES} score, and \texttt{SimpleEstimator} with $\alpha=1$ \\
        bnclassify & 0.4.8 & \texttt{aode} and \texttt{tan\_cl} with the log-likelihood score, parameters by \texttt{lp} with \texttt{smooth=1} \\
        ALR code & -- & \texttt{wdAnJE -S A2JE -I Flat}, with \texttt{-P MAP} for \AnJE[2] and \texttt{-P wCCBN} for ALR$^2$ \\
        BayesNet & 1.4.0 & \texttt{AODE} and \texttt{A2DE} averaging the posteriors of the components, \texttt{TAN}, \texttt{KDB(2, -1)}, additive smoothing with $\alpha=1$ \\
        endgame-ml & 1.3.2 & \texttt{TANClassifier(smoothing=1)}, \texttt{KDBClassifier(k=2, smoothing="laplace")}, both with \texttt{auto\_discretize=False} and no cap on the cardinality, so that they keep the shared discrete data \\
        bayesclass & 0.1.0 & \texttt{TAN()}, \texttt{KDB(k=2, theta=0)} on pgmpy 0.1.23, parameters with the K2 prior \\
        pyAgrum & 3.3.2 & \texttt{BNClassifier} with \texttt{learningMethod="NaiveBayes"} or \texttt{"TAN"}, \texttt{prior="Smoothing"}, \texttt{priorWeight=1}, and the domain of every attribute declared without discretisation; \texttt{threshold\_} set to 0.5 so that binary posteriors are not recalibrated \\
        pgmpy & 1.1.2 & \texttt{DiscreteBayesianNetwork} on the \NB structure or that of \texttt{TreeSearch(estimator\_type="tan")}, parameters by \texttt{DiscreteBayesianEstimator} with the K2 prior \\
        bnlearn & 5.2.1 & Structure by \texttt{naive.bayes} or \texttt{tree.bayes}, tables with one pseudo-count per cell set through \texttt{custom.fit} \\
        \sklearn & 1.9.1 & \texttt{CategoricalNB(alpha=1)} with \texttt{min\_categories} set to the domain of every attribute \\
        \bottomrule
    \end{tabular}
\end{table}

\section{Detailed Results} \label{app:results}
\begin{figure}[p]
    \centering
    \includegraphics[width=0.68\linewidth]{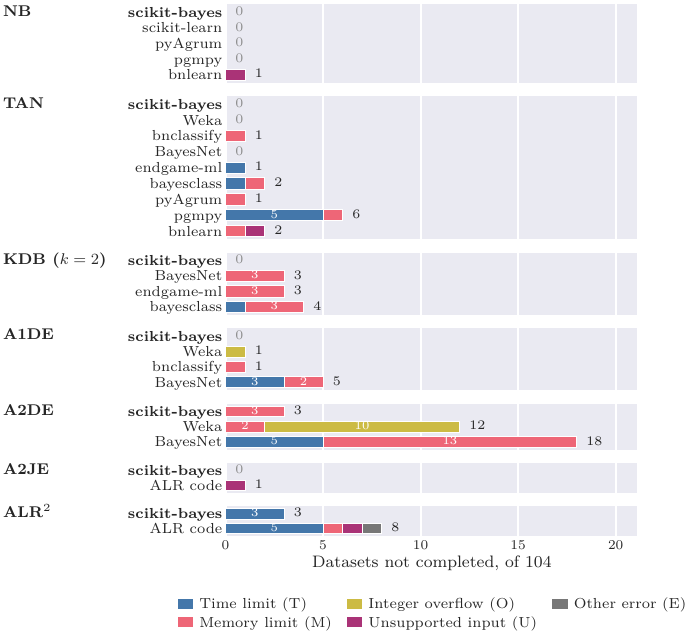}
    \caption{Datasets not completed by each implementation, by cause.} \label{fig:failures}
    \vspace{0.6em}
    \includegraphics[width=0.98\linewidth]{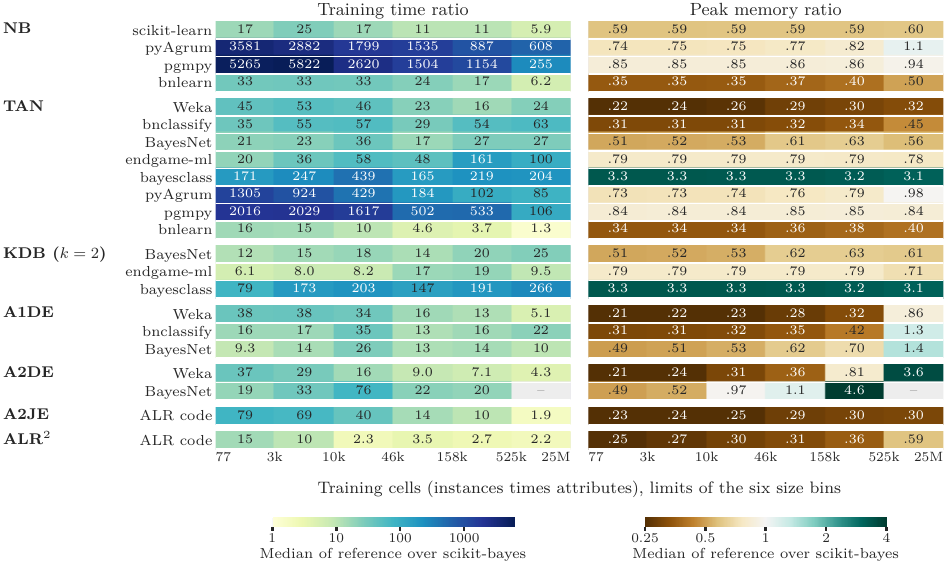}
    \caption{Training time and peak memory of each reference over those of \skbayes: median per size bin over the datasets both completed (bins of at least five).} \label{fig:ratios}
\end{figure}

\Cref{tab:comparison} gives the values behind \cref{fig:summary}. \Cref{fig:failures} summarises the number of failures of each implementation over all datasets, classified according to the reason found in the output log files. The twelve-hour time limit was reached by bayesclass on two datasets (it performs variable elimination for each instance to be classified) and by both implementations of \ALRn on the largest datasets. For some of the largest datasets, the various \AnDE ensembles of BayesNet exceeded either the time or the memory limit. The \AnDE[2] of Weka failed for most datasets with large numbers of attributes, mostly due to the overflow of a 32-bit integer giving the position in its counts table. endgame-ml stores dense conditional tables, and so exceeded available memory (that is, arrays of up to 32~TiB could not be allocated by NumPy) for KDB on Amazon Employee, KDD Upselling and Pioneer, all with attributes taking hundreds or thousands of different values, and took more than twelve hours to fit TAN on KDD Upselling. The maximum size of table for the ALR code was too small for KDD Upselling, and its native optimiser crashed on Amazon Employee. bnlearn would not run on Hill-Valley after discretisation reduced all attributes to a single state. TAN took more than twelve hours with pgmpy for five of the six datasets with 500 or more attributes, and on KDD Upselling it exceeded the memory limit with bnclassify, bayesclass, pyAgrum, pgmpy and bnlearn. \skbayes completed all datasets with every model except \AnDE[2], where three exceeded the memory limit, and ALR$^2$, where three exceeded the time limit.

\begin{table}[!tb]
    \caption{\skbayes against each implementation: datasets completed by each and, on the $N$ both completed, median share of test instances with the same class, mean accuracy, and median time and memory ratios (reference over \skbayes).} \label{tab:comparison}
    \centering
    \footnotesize
    \renewcommand{\arraystretch}{0.92}
    \resizebox{0.9\linewidth}{!}{\begin{tabular}{@{}l l r r r r r r r@{}}
\toprule
\textsc{\bfseries Model} & \textsc{\bfseries Reference} & \textsc{\bfseries Completed} & $N$ & \textsc{\bfseries Same} & \multicolumn{2}{c}{\textsc{\bfseries Accuracy}} & \textsc{\bfseries Time} & \textsc{\bfseries Memory} \\
\cmidrule(lr){6-7}
& & \textsc{\bfseries Ours/Ref.} & & \textsc{\bfseries Class (\%)} & \textsc{\bfseries Ours} & \textsc{\bfseries Ref.} & \textsc{\bfseries Ratio} & \textsc{\bfseries Ratio} \\
\midrule
NB & scikit-learn & 104/104 & 104 & 100.0 & 0.788 & 0.788 & 13.6 & 0.59 \\
 & pyAgrum & 104/104 & 104 & 100.0 & 0.788 & 0.787 & 1920 & 0.76 \\
 & pgmpy & 104/104 & 104 & 100.0 & 0.788 & 0.787 & 2128 & 0.86 \\
 & bnlearn & 104/103 & 103 & 100.0 & 0.791 & 0.791 & 28.2 & 0.36 \\
\midrule
TAN & Weka & 104/104 & 104 & 98.6 & 0.825 & 0.828 & 28.7 & 0.28 \\
 & bnclassify & 104/103 & 103 & 100.0 & 0.824 & 0.823 & 49.6 & 0.31 \\
 & BayesNet & 104/104 & 104 & 99.8 & 0.825 & 0.826 & 24.3 & 0.55 \\
 & endgame-ml & 104/103 & 103 & 99.8 & 0.824 & 0.826 & 51.2 & 0.79 \\
 & bayesclass & 104/102 & 102 & 100.0 & 0.823 & 0.818 & 221 & 3.28 \\
 & pyAgrum & 104/103 & 103 & 98.3 & 0.824 & 0.822 & 362 & 0.74 \\
 & pgmpy & 104/98 & 98 & 100.0 & 0.821 & 0.817 & 1487 & 0.84 \\
 & bnlearn & 104/102 & 102 & 100.0 & 0.827 & 0.826 & 7.5 & 0.35 \\
\midrule
KDB ($k=2$) & BayesNet & 104/101 & 101 & 100.0 & 0.824 & 0.824 & 15.4 & 0.54 \\
 & endgame-ml & 104/101 & 101 & 90.8 & 0.824 & 0.805 & 10.0 & 0.79 \\
 & bayesclass & 104/100 & 100 & 92.3 & 0.822 & 0.816 & 166 & 3.29 \\
\midrule
A1DE & Weka & 104/103 & 103 & 99.0 & 0.825 & 0.830 & 23.3 & 0.27 \\
 & bnclassify & 104/103 & 103 & 100.0 & 0.825 & 0.825 & 16.9 & 0.34 \\
 & BayesNet & 104/99 & 99 & 97.8 & 0.824 & 0.817 & 13.8 & 0.57 \\
\midrule
A2DE & Weka & 101/92 & 92 & 98.7 & 0.829 & 0.832 & 16.9 & 0.33 \\
 & BayesNet & 101/86 & 86 & 97.1 & 0.829 & 0.821 & 26.6 & 0.70 \\
\midrule
A2JE & ALR code & 104/103 & 103 & 100.0 & 0.814 & 0.814 & 28.0 & 0.25 \\
\midrule
ALR$^2$ & ALR code & 101/96 & 96 & 97.9 & 0.836 & 0.835 & 4.0 & 0.30 \\
\bottomrule
\end{tabular}
}
\end{table}

\begin{figure}[!t]
    \centering
    \includegraphics[width=\linewidth]{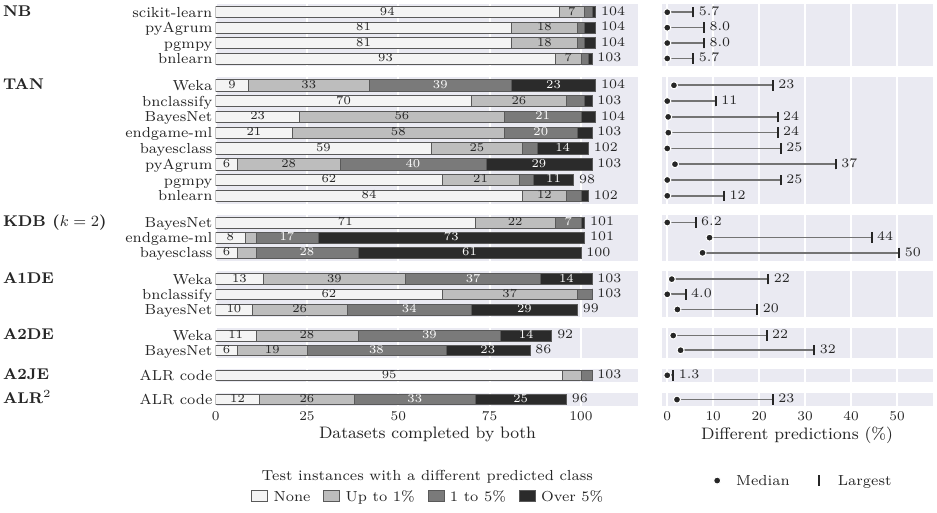}
    \caption{Datasets of each pair of \skbayes and a reference by share of test instances with a different predicted class, with the median and the largest share.} \label{fig:agreement}
\end{figure}

\Cref{fig:ratios} compares each other implementation with \skbayes, restricted to datasets successfully completed by both, to avoid the bias of~\cref{fig:bench} towards implementations that fail on the largest datasets. The time ratios are greater than one in every size bin, and for TAN the time ratio of endgame-ml to \skbayes tends to increase with dataset size. Ratios of peak memory are less than one for smaller datasets, except for bayesclass, which reflects the fixed base memory usage of Python, and tend to one or more for the largest datasets for the various \AnDE ensembles, while those of the ALR code to \skbayes range from a quarter to 0.6. \Cref{fig:agreement} groups the datasets of each pair by the proportion of test instances classified differently by the two implementations compared. The \NB produced by \skbayes differs from that of \sklearn for a small number of datasets, including Audiology. In each of these datasets at least one value of an attribute is absent from one or more folds; since \skbayes learns a table including only the values observed in the training fold, its smoothed estimated probabilities differ from those of the other implementations, which were all given the full set of possible values. Medians of training time and of peak memory, for each implementation and dataset, are given in \crefrange{tab:app-nb}{tab:app-alr}.

{\scriptsize
\setlength{\tabcolsep}{1.7pt}
\setlength{\LTpost}{4pt}
\begin{longtable}{@{}l r r r r r r r r r r@{}}
\caption{NB: median training time (s) and peak memory (MB) over the five folds; a letter gives the cause (\cref{fig:failures}) when some fold did not finish.} \label{tab:app-nb} \\
\toprule
\textsc{\bfseries Dataset} & \multicolumn{2}{c}{scikit-bayes} & \multicolumn{2}{c}{scikit-learn} & \multicolumn{2}{c}{pyAgrum} & \multicolumn{2}{c}{pgmpy} & \multicolumn{2}{c}{bnlearn} \\
\cmidrule(lr){2-3} \cmidrule(lr){4-5} \cmidrule(lr){6-7} \cmidrule(lr){8-9} \cmidrule(lr){10-11}
 & {Time} & {Mem.} & {Time} & {Mem.} & {Time} & {Mem.} & {Time} & {Mem.} & {Time} & {Mem.} \\
\midrule
\endfirsthead
\multicolumn{11}{@{}l}{\small\itshape NB (continued)} \\
\toprule
\textsc{\bfseries Dataset} & \multicolumn{2}{c}{scikit-bayes} & \multicolumn{2}{c}{scikit-learn} & \multicolumn{2}{c}{pyAgrum} & \multicolumn{2}{c}{pgmpy} & \multicolumn{2}{c}{bnlearn} \\
\cmidrule(lr){2-3} \cmidrule(lr){4-5} \cmidrule(lr){6-7} \cmidrule(lr){8-9} \cmidrule(lr){10-11}
 & {Time} & {Mem.} & {Time} & {Mem.} & {Time} & {Mem.} & {Time} & {Mem.} & {Time} & {Mem.} \\
\midrule
\endhead
\bottomrule
\endfoot
Abalone & 0.0024 & 236 & 0.029 & 140 & 10.3 & 179 & 147 & 203 & 0.075 & 85 \\
Adult & 0.014 & 245 & 0.061 & 147 & 96.2 & 244 & 139 & 219 & 0.13 & 123 \\
Amazon Employee & 0.019 & 240 & 0.039 & 144 & 30.1 & 220 & 127 & 214 & 0.10 & 104 \\
Annealing & 0.0027 & 237 & 1.09 & 140 & 24.3 & 177 & 79.5 & 204 & 0.10 & 84 \\
Audiology & 0.0031 & 237 & 1.27 & 140 & 15.3 & 178 & 161 & 203 & 0.30 & 83 \\
Auto Imports & 0.0021 & 238 & 1.17 & 139 & 17.0 & 176 & 71.4 & 202 & 0.094 & 83 \\
Balance Scale & 0.0017 & 238 & 1.10 & 139 & 27.7 & 176 & 147 & 202 & 0.051 & 83 \\
Bank Marketing & 0.022 & 245 & 1.53 & 147 & 82.7 & 250 & 67.8 & 219 & 0.14 & 126 \\
\end{longtable}

\begin{longtable}{@{}l r r r r r r r r r r r r@{}}
\caption{TAN: median training time (s) and peak memory (MB) over the five folds; a letter gives the cause (\cref{fig:failures}) when some fold did not finish.} \label{tab:app-tan} \\
\toprule
\textsc{\bfseries Dataset} & \multicolumn{2}{c}{scikit-bayes} & \multicolumn{2}{c}{Weka} & \multicolumn{2}{c}{bnclassify} & \multicolumn{2}{c}{BayesNet} & \multicolumn{2}{c}{endgame-ml} & \multicolumn{2}{c}{bayesclass} \\
\cmidrule(lr){2-3} \cmidrule(lr){4-5} \cmidrule(lr){6-7} \cmidrule(lr){8-9} \cmidrule(lr){10-11} \cmidrule(lr){12-13}
 & {Time} & {Mem.} & {Time} & {Mem.} & {Time} & {Mem.} & {Time} & {Mem.} & {Time} & {Mem.} & {Time} & {Mem.} \\
\midrule
\endfirsthead
\multicolumn{13}{@{}l}{\small\itshape TAN (continued)} \\
\toprule
\textsc{\bfseries Dataset} & \multicolumn{2}{c}{scikit-bayes} & \multicolumn{2}{c}{Weka} & \multicolumn{2}{c}{bnclassify} & \multicolumn{2}{c}{BayesNet} & \multicolumn{2}{c}{endgame-ml} & \multicolumn{2}{c}{bayesclass} \\
\cmidrule(lr){2-3} \cmidrule(lr){4-5} \cmidrule(lr){6-7} \cmidrule(lr){8-9} \cmidrule(lr){10-11} \cmidrule(lr){12-13}
 & {Time} & {Mem.} & {Time} & {Mem.} & {Time} & {Mem.} & {Time} & {Mem.} & {Time} & {Mem.} & {Time} & {Mem.} \\
\midrule
\endhead
\bottomrule
\endfoot
Abalone & 0.0073 & 242 & 0.43 & 61 & 0.12 & 76 & 0.093 & 145 & 0.32 & 192 & 0.73 & 796 \\
Adult & 0.12 & 261 & 1.22 & 83 & 0.49 & 104 & 0.73 & 163 & 6.09 & 203 & 3.29 & 808 \\
Amazon Employee & 0.16 & 254 & 40.0 & 1517 & 57.1 & 4766 & 3.36 & 880 & 6805 & 1055 & \multicolumn{2}{c}{T} \\
Annealing & 0.022 & 243 & 0.50 & 68 & 1.65 & 76 & 1.11 & 127 & 1.27 & 192 & 15.2 & 799 \\
Audiology & 0.028 & 242 & 0.66 & 70 & 11.7 & 90 & 13.9 & 126 & 10.7 & 192 & 207 & 795 \\
Auto Imports & 0.017 & 242 & 0.33 & 66 & 0.88 & 76 & 0.57 & 123 & 1.19 & 192 & 8.21 & 798 \\
Balance Scale & 0.0033 & 240 & 0.18 & 54 & 0.065 & 76 & 0.025 & 125 & 0.032 & 192 & 0.22 & 795 \\
Bank Marketing & 0.12 & 262 & 1.17 & 82 & 0.54 & 107 & 0.76 & 164 & 4.61 & 203 & 3.83 & 810 \\
\end{longtable}

\begin{longtable}{@{}l r r r r r r r r@{}}
\caption{TAN: median training time (s) and peak memory (MB) over the five folds; a letter gives the cause (\cref{fig:failures}) when some fold did not finish.} \label{tab:app-tanb} \\
\toprule
\textsc{\bfseries Dataset} & \multicolumn{2}{c}{scikit-bayes} & \multicolumn{2}{c}{pyAgrum} & \multicolumn{2}{c}{pgmpy} & \multicolumn{2}{c}{bnlearn} \\
\cmidrule(lr){2-3} \cmidrule(lr){4-5} \cmidrule(lr){6-7} \cmidrule(lr){8-9}
 & {Time} & {Mem.} & {Time} & {Mem.} & {Time} & {Mem.} & {Time} & {Mem.} \\
\midrule
\endfirsthead
\multicolumn{9}{@{}l}{\small\itshape TAN (continued)} \\
\toprule
\textsc{\bfseries Dataset} & \multicolumn{2}{c}{scikit-bayes} & \multicolumn{2}{c}{pyAgrum} & \multicolumn{2}{c}{pgmpy} & \multicolumn{2}{c}{bnlearn} \\
\cmidrule(lr){2-3} \cmidrule(lr){4-5} \cmidrule(lr){6-7} \cmidrule(lr){8-9}
 & {Time} & {Mem.} & {Time} & {Mem.} & {Time} & {Mem.} & {Time} & {Mem.} \\
\midrule
\endhead
\bottomrule
\endfoot
Abalone & 0.0073 & 242 & 11.0 & 179 & 24.5 & 205 & 0.082 & 85 \\
Adult & 0.12 & 261 & 26.1 & 244 & 14.0 & 224 & 0.18 & 126 \\
Amazon Employee & 0.16 & 254 & 164 & 3616 & 14.2 & 3604 & 41.1 & 2851 \\
Annealing & 0.022 & 243 & 16.9 & 177 & 45.7 & 205 & 0.17 & 84 \\
Audiology & 0.028 & 242 & 8.31 & 178 & 593 & 205 & 0.68 & 84 \\
Auto Imports & 0.017 & 242 & 10.4 & 177 & 21.8 & 204 & 0.28 & 83 \\
Balance Scale & 0.0033 & 240 & 9.65 & 176 & 12.6 & 204 & 0.060 & 83 \\
Bank Marketing & 0.12 & 262 & 29.9 & 250 & 11.5 & 225 & 0.20 & 126 \\
\end{longtable}

\begin{longtable}{@{}l r r r r r r r r@{}}
\caption{KDB ($k=2$): median training time (s) and peak memory (MB) over the five folds; a letter gives the cause (\cref{fig:failures}) when some fold did not finish.} \label{tab:app-kdb2} \\
\toprule
\textsc{\bfseries Dataset} & \multicolumn{2}{c}{scikit-bayes} & \multicolumn{2}{c}{BayesNet} & \multicolumn{2}{c}{endgame-ml} & \multicolumn{2}{c}{bayesclass} \\
\cmidrule(lr){2-3} \cmidrule(lr){4-5} \cmidrule(lr){6-7} \cmidrule(lr){8-9}
 & {Time} & {Mem.} & {Time} & {Mem.} & {Time} & {Mem.} & {Time} & {Mem.} \\
\midrule
\endfirsthead
\multicolumn{9}{@{}l}{\small\itshape KDB ($k=2$) (continued)} \\
\toprule
\textsc{\bfseries Dataset} & \multicolumn{2}{c}{scikit-bayes} & \multicolumn{2}{c}{BayesNet} & \multicolumn{2}{c}{endgame-ml} & \multicolumn{2}{c}{bayesclass} \\
\cmidrule(lr){2-3} \cmidrule(lr){4-5} \cmidrule(lr){6-7} \cmidrule(lr){8-9}
 & {Time} & {Mem.} & {Time} & {Mem.} & {Time} & {Mem.} & {Time} & {Mem.} \\
\midrule
\endhead
\bottomrule
\endfoot
Abalone & 0.0091 & 241 & 0.090 & 146 & 0.18 & 192 & 0.77 & 794 \\
Adult & 0.13 & 262 & 0.73 & 165 & 3.41 & 203 & 3.62 & 812 \\
Amazon Employee & 0.21 & 256 & \multicolumn{2}{c}{M} & \multicolumn{2}{c}{M} & \multicolumn{2}{c}{M} \\
Annealing & 0.029 & 242 & 1.10 & 128 & 0.21 & 192 & 15.3 & 799 \\
Audiology & 0.040 & 241 & 14.1 & 126 & 0.21 & 192 & 208 & 796 \\
Auto Imports & 0.022 & 242 & 0.57 & 125 & 0.069 & 193 & 8.46 & 799 \\
Balance Scale & 0.0040 & 241 & 0.039 & 124 & 0.028 & 192 & 0.24 & 796 \\
Bank Marketing & 0.14 & 262 & 0.78 & 164 & 3.59 & 203 & 4.11 & 810 \\
\end{longtable}

\begin{longtable}{@{}l r r r r r r r r@{}}
\caption{A1DE: median training time (s) and peak memory (MB) over the five folds; a letter gives the cause (\cref{fig:failures}) when some fold did not finish.} \label{tab:app-a1de} \\
\toprule
\textsc{\bfseries Dataset} & \multicolumn{2}{c}{scikit-bayes} & \multicolumn{2}{c}{Weka} & \multicolumn{2}{c}{bnclassify} & \multicolumn{2}{c}{BayesNet} \\
\cmidrule(lr){2-3} \cmidrule(lr){4-5} \cmidrule(lr){6-7} \cmidrule(lr){8-9}
 & {Time} & {Mem.} & {Time} & {Mem.} & {Time} & {Mem.} & {Time} & {Mem.} \\
\midrule
\endfirsthead
\multicolumn{9}{@{}l}{\small\itshape A1DE (continued)} \\
\toprule
\textsc{\bfseries Dataset} & \multicolumn{2}{c}{scikit-bayes} & \multicolumn{2}{c}{Weka} & \multicolumn{2}{c}{bnclassify} & \multicolumn{2}{c}{BayesNet} \\
\cmidrule(lr){2-3} \cmidrule(lr){4-5} \cmidrule(lr){6-7} \cmidrule(lr){8-9}
 & {Time} & {Mem.} & {Time} & {Mem.} & {Time} & {Mem.} & {Time} & {Mem.} \\
\midrule
\endhead
\bottomrule
\endfoot
Abalone & 0.0057 & 243 & 0.24 & 58 & 0.20 & 76 & 0.049 & 141 \\
Adult & 0.067 & 253 & 0.84 & 81 & 0.42 & 119 & 0.34 & 164 \\
Amazon Employee & 0.40 & 431 & 11.3 & 2615 & 19.9 & 3673 & 6.47 & 2652 \\
Annealing & 0.0078 & 242 & 0.30 & 58 & 0.50 & 78 & 0.56 & 126 \\
Audiology & 0.0092 & 244 & 0.37 & 67 & 1.80 & 82 & 1.96 & 133 \\
Auto Imports & 0.0053 & 244 & 0.20 & 55 & 0.23 & 77 & 0.25 & 120 \\
Balance Scale & 0.0038 & 242 & 0.18 & 52 & 0.027 & 76 & 0.0055 & 121 \\
Bank Marketing & 0.068 & 253 & 0.94 & 86 & 0.52 & 130 & 0.45 & 177 \\
\end{longtable}

\begin{longtable}{@{}l r r r r r r@{}}
\caption{A2DE: median training time (s) and peak memory (MB) over the five folds; a letter gives the cause (\cref{fig:failures}) when some fold did not finish.} \label{tab:app-a2de} \\
\toprule
\textsc{\bfseries Dataset} & \multicolumn{2}{c}{scikit-bayes} & \multicolumn{2}{c}{Weka} & \multicolumn{2}{c}{BayesNet} \\
\cmidrule(lr){2-3} \cmidrule(lr){4-5} \cmidrule(lr){6-7}
 & {Time} & {Mem.} & {Time} & {Mem.} & {Time} & {Mem.} \\
\midrule
\endfirsthead
\multicolumn{7}{@{}l}{\small\itshape A2DE (continued)} \\
\toprule
\textsc{\bfseries Dataset} & \multicolumn{2}{c}{scikit-bayes} & \multicolumn{2}{c}{Weka} & \multicolumn{2}{c}{BayesNet} \\
\cmidrule(lr){2-3} \cmidrule(lr){4-5} \cmidrule(lr){6-7}
 & {Time} & {Mem.} & {Time} & {Mem.} & {Time} & {Mem.} \\
\midrule
\endhead
\bottomrule
\endfoot
Abalone & 0.020 & 244 & 0.34 & 61 & 0.13 & 146 \\
Adult & 0.27 & 261 & 1.46 & 121 & 2.45 & 357 \\
Amazon Employee & 2.36 & 1084 & \multicolumn{2}{c}{O} & \multicolumn{2}{c}{M} \\
Annealing & 0.062 & 253 & 0.94 & 122 & 11.0 & 520 \\
Audiology & 0.16 & 289 & 3.03 & 1156 & 57.5 & 737 \\
Auto Imports & 0.024 & 246 & 0.62 & 118 & 2.88 & 164 \\
Balance Scale & 0.0040 & 243 & 0.18 & 52 & 0.030 & 122 \\
Bank Marketing & 0.28 & 256 & 1.30 & 96 & 3.63 & 428 \\
\end{longtable}

\begin{longtable}{@{}l r r r r@{}}
\caption{A2JE: median training time (s) and peak memory (MB) over the five folds; a letter gives the cause (\cref{fig:failures}) when some fold did not finish.} \label{tab:app-a2je} \\
\toprule
\textsc{\bfseries Dataset} & \multicolumn{2}{c}{scikit-bayes} & \multicolumn{2}{c}{ALR code} \\
\cmidrule(lr){2-3} \cmidrule(lr){4-5}
 & {Time} & {Mem.} & {Time} & {Mem.} \\
\midrule
\endfirsthead
\multicolumn{5}{@{}l}{\small\itshape A2JE (continued)} \\
\toprule
\textsc{\bfseries Dataset} & \multicolumn{2}{c}{scikit-bayes} & \multicolumn{2}{c}{ALR code} \\
\cmidrule(lr){2-3} \cmidrule(lr){4-5}
 & {Time} & {Mem.} & {Time} & {Mem.} \\
\midrule
\endhead
\bottomrule
\endfoot
Abalone & 0.0035 & 238 & 0.21 & 60 \\
Adult & 0.055 & 247 & 0.44 & 82 \\
Amazon Employee & 0.69 & 274 & 24.7 & 1962 \\
Annealing & 0.0070 & 242 & 0.24 & 60 \\
Audiology & 0.047 & 252 & 0.35 & 64 \\
Auto Imports & 0.0045 & 241 & 0.22 & 58 \\
Balance Scale & 0.0021 & 239 & 0.17 & 56 \\
Bank Marketing & 0.055 & 249 & 0.42 & 83 \\
\end{longtable}

\begin{longtable}{@{}l r r r r@{}}
\caption{ALR$^2$: median training time (s) and peak memory (MB) over the five folds; a letter gives the cause (\cref{fig:failures}) when some fold did not finish.} \label{tab:app-alr} \\
\toprule
\textsc{\bfseries Dataset} & \multicolumn{2}{c}{scikit-bayes} & \multicolumn{2}{c}{ALR code} \\
\cmidrule(lr){2-3} \cmidrule(lr){4-5}
 & {Time} & {Mem.} & {Time} & {Mem.} \\
\midrule
\endfirsthead
\multicolumn{5}{@{}l}{\small\itshape ALR$^2$ (continued)} \\
\toprule
\textsc{\bfseries Dataset} & \multicolumn{2}{c}{scikit-bayes} & \multicolumn{2}{c}{ALR code} \\
\cmidrule(lr){2-3} \cmidrule(lr){4-5}
 & {Time} & {Mem.} & {Time} & {Mem.} \\
\midrule
\endhead
\bottomrule
\endfoot
Abalone & 8.83 & 242 & 18.5 & 74 \\
Adult & 294 & 268 & 634 & 90 \\
Amazon Employee & 4.63 & 356 & \multicolumn{2}{c}{E} \\
Annealing & 0.56 & 249 & 3.03 & 68 \\
Audiology & 2.05 & 311 & 16.6 & 141 \\
Auto Imports & 0.12 & 240 & 1.40 & 72 \\
Balance Scale & 0.11 & 240 & 0.76 & 62 \\
Bank Marketing & 379 & 268 & 844 & 88 \\
\end{longtable}

}

\clearpage
\vskip 0.2in
\bibliography{refs}

\end{document}